\documentclass[letterpaper]{article} %
\usepackage{aaai2027}  %
\usepackage[hyphens]{url}  %
\usepackage{graphicx} %
\usepackage{natbib}  %
\usepackage{caption} %
\usepackage{booktabs}

\usepackage{amsmath,amssymb,amsfonts}
\usepackage{dsfont}
\usepackage{textcomp}
\usepackage{xcolor}
\usepackage{colortbl}
\usepackage{tcolorbox}
\newtheorem{proposition}{Proposition}
\newtcolorbox{rqbox}{colback=gray!10, colframe=gray!70, boxrule=0.5pt, arc=1pt, left=4pt, right=4pt, top=3pt, bottom=3pt}

\newif\ifworkshopnotice
\workshopnoticetrue
\ifworkshopnotice
  \copyrighttext{Accepted at the AAAI-27 Workshop on Multi-Objective and Multi-Task Optimization for Robust AI.}
\fi

\title{A Reliable Reading of LLMs' Internal Representation of Code Correctness}
\author{
    Xing Shen, Jing Hu, Yifan Qin, Verena Kantere, Changjian Shui
}
\affiliations{
    University of Ottawa\\
    xshen062@uottawa.ca, vkantere@uottawa.ca, cshui@uottawa.ca
}

\begin{document}

\maketitle

\begin{abstract}
Large language models (LLMs) encode information about the correctness of code in their hidden states, and this information can be read out along a linear direction. The existing reading method extracts such a direction at every layer and keeps the single layer that performs best on a small set of labeled validation tasks. Because labeled programs are costly, this choice is made from a few dozen tasks, so the selected layer and the resulting reading change with the tasks that happen to be labeled, and the reading gives no indication of this uncertainty. We propose Bayesian Linear Artificial Tomography (BayesLAT), which fits a Bayesian model to the scores of every layer and combines the layers by Bayesian model averaging, yielding a probability distribution over the candidate implementations of a task. We evaluate BayesLAT on HumanEval and BigCodeBench with Qwen2.5-Coder-7B-Instruct and Llama-3.2-3B-Instruct. BayesLAT identifies the correct implementation more often than existing methods in every setting and assigns a higher probability to it. It is also more stable across labeled sets, with the largest advantage when labeled tasks are scarce, and both the evidence-based choice of layers and the averaging over layers contribute to this gain. Ranking tasks by the confidence of BayesLAT leaves fewer errors among the most confident tasks. Accounting for the uncertainty in how the internal representation is read thus makes the correctness signal of an LLM more reliable to read from few labels, which is a prerequisite for using this signal in code assessment tools.
\end{abstract}

\begin{links}
    \link{Code and Appendix}{https://github.com/xingbpshen/bayesian-linear-artificial-tomography}
\end{links}

\section{Introduction}
\label{sec:intro}

LLM-based coding assistants now write code ranging from single lines to entire functions \citep{barke2023grounded}, and their output already appears in real open-source projects, sometimes with security weaknesses \citep{fu2025security}. Yet the signals a model exposes are unreliable guides to whether its code is correct. Its confidence scores are often poorly calibrated \citep{spiess2025calibration}, and even on a simple list-processing task it can prefer a buggy implementation over a correct one \citep{ribeiro2026internal}. Both signals come from what the model outputs, which leaves open whether its internal states carry information about correctness that the output does not reveal. Representation engineering has shown that LLMs encode high-level concepts such as truthfulness in their hidden states and that these concepts can be read out with simple linear methods \citep{zou2023repe}. Building on this idea, \citet{ribeiro2026internal} ask whether LLMs develop internal representations of code correctness. By contrasting the hidden states of correct and incorrect programs, they extract a direction associated with correctness and find that it separates correct from incorrect implementations better than the model's output probabilities or verbalized confidence.

Probing studies have shown that what we learn about a representation depends on how it is read, and that the effect of the amount of probing data is poorly understood \citep{belinkov2022probing}. For code correctness, labeled programs are costly because each typically needs executable tests and a verified implementation, so the reading of Ribeiro et al.\ is fitted and tuned on only a handful of them. Among the layers of the LLM, it keeps the one that performs best on a small validation set, and choices tuned on so little data can overfit the data they were tuned on \citep{cawley2010overfitting}. The measured strength of the correctness signal may then vary from one small labeled sample to another and partly reflect the sample rather than the model, yet the reading reports a single result without any indication of this uncertainty. It is therefore open whether an LLM's internal representation of code correctness can be read reliably when only a handful of labeled programs are available, and whether accounting for the uncertainty in how it is read makes the reading more accurate and more stable.

We propose Bayesian Linear Artificial Tomography (BayesLAT), a reading procedure for this small-data regime. BayesLAT extracts a correctness direction at every layer of the LLM from the differences between the hidden states of correct and incorrect implementations, and it treats the choice of layer as a source of uncertainty rather than a decision to be made from scarce data. For every layer, it models how the layer's scores relate to the probability that a candidate is the correct one, and it combines all layers through Bayesian model averaging \citep{hoeting1999bma}, weighting each layer by its posterior probability given the labeled tasks. The result is a probability distribution over the candidate implementations of a task. We call a reading reliable if it is accurate on average, stays accurate across different labeled sets, and is more confident on the tasks it reads correctly than on those it reads incorrectly. Because BayesLAT outputs probabilities, its readings can also be scored with the log-likelihood, which measures the correctness signal more finely than top-1 accuracy.

We evaluate BayesLAT on HumanEval \citep{chen2021codex} and BigCodeBench \citep{zhuo2025bigcodebench} with Qwen2.5-Coder-7B-Instruct \citep{hui2024qwen25coder} and Llama-3.2-3B-Instruct \citep{grattafiori2024llama} and compare it with baseline methods. BayesLAT identifies the correct implementation more often in every setting and assigns a higher probability to it. Its accuracy varies less across labeled sets, and its advantage is most pronounced when labeled tasks are scarce. Choosing layers by their evidence and averaging over layers both contribute to this gain. Ranking tasks by the confidence of BayesLAT also leaves fewer errors among the most confident tasks, so more tasks can be kept at the same error rate. For software engineering, internal correctness signals can only support future code assessment tools if they can be read reliably from few labeled examples, and our study addresses this prerequisite.

\section{Related Work}
\label{sec:related}

We review three lines of related work: correctness signals derived from model outputs, methods for reading code correctness from internal representations, and probing and model selection in low-data settings.

\subsection{Correctness Signals From Model Outputs}

Several studies judge the correctness of generated code from what the model outputs. \citet{spiess2025calibration} show that the token probabilities and the verbalized confidence of code models are often poorly calibrated with respect to correctness. \citet{jeong2026selective} use output-based scores such as sequence log-probabilities to decide whether to accept a generated program, with a high-probability bound on the rate of incorrect programs among those accepted. These signals come from the output alone, whereas we read correctness from the hidden states.

\subsection{Internal Representations of Code Correctness}

Representation engineering reads high-level concepts from the hidden states of LLMs through linear directions \citep{zou2023repe}. \citet{ribeiro2026internal} apply it to code correctness, and a follow-up study \citep{ribeiro2026robustness} examines how the reading depends on choices such as the method that finds the direction, the token position at which it is read, and the wording of the prompt. \citet{kadavath2022know} show that an LLM can be trained to predict from the prompt alone, before it generates an answer, whether it will answer correctly, including on Python function synthesis. Other work trains supervised probes on thousands of labeled programs. OPENIA \citep{bui2025openia} trains a classifier on the hidden state of the last layer, and AutoProbe \citep{vu2025autoprobe} learns attention weights over the internal states of all layers and token positions. PtTrust \citep{huang2025pttrust} reduces the need for labels by pre-training on unlabeled code before it trains a risk predictor on a small labeled set, and \citet{gros2025localized} turn the outputs of probes into calibrated probabilities with Platt scaling. BayesLAT instead works with a few dozen labeled tasks, keeps the directions of Ribeiro et al., and obtains probabilities from the posterior of a Bayesian model over layers without a separate calibration set.

\subsection{Probing and Model Selection With Little Data}

\citet{belinkov2022probing} notes that the conclusions of a probing study depend on how the representation is read and that the effect of the amount of probing data is poorly understood. With few labeled tasks, choosing a configuration by its validation score overfits the validation data \citep{cawley2010overfitting}, which is how the layer selection of Ribeiro et al.\ can fail. Bayesian model averaging \citep{hoeting1999bma}, with the evidence of each model computed by the Laplace approximation \citep{mackay1992bayesian}, weights the models by how well they explain all labeled data instead of selecting one of them. BayesLAT applies these tools to reading an LLM's internal representation of code correctness.

\section{Problem Formulation}
\label{sec:setup}

We study a frozen LLM $f$ with $L$ transformer layers. Each program $x$ is given to $f$ inside a prompt, and $h_\ell(x) \in \mathbb{R}^{d}$ denotes the hidden state of the final prompt token at layer $\ell \in \{1, \dots, L\}$. These hidden states are fixed features of the program.

A coding task $t$ consists of a natural language description and a set of $K_t$ candidate implementations $\mathcal{X}_t = \{x_{t,1}, \dots, x_{t,K_t}\}$, exactly one of which passes the task's tests. We denote the index of this candidate by $y_t \in \{1, \dots, K_t\}$ and the hidden states of all candidates by $H_t = \{h_\ell(x_{t,k})\}_{\ell \le L,\, k \le K_t}$. A \emph{reading} is a function $r$ that maps $H_t$ to a probability vector $r(H_t)$ over the candidates, where $r_k(H_t)$ is the probability that candidate $k$ is the correct one. The reading predicts $\hat{y}_t = \arg\max_k r_k(H_t)$ and reports the confidence $c_t = \max_k r_k(H_t)$. Readings that output unnormalized scores instead of probabilities are evaluated through their ranking alone.

A reading is fitted on a labeled set $\mathcal{D} = \{(\mathcal{X}_t, y_t)\}_{t=1}^{n}$ and evaluated on a disjoint set of test tasks $\mathcal{T}$. We measure its top-1 accuracy
\begin{equation}
\mathrm{Acc}(r) = \frac{1}{|\mathcal{T}|} \sum_{t \in \mathcal{T}} \mathds{1}\left[\hat{y}_t = y_t\right]
\end{equation}
and, for probabilistic readings, the negative log-likelihood of the correct candidate
\begin{equation}
\mathrm{NLL}(r) = -\frac{1}{|\mathcal{T}|} \sum_{t \in \mathcal{T}} \log r_{y_t}(H_t).
\end{equation}
The NLL also rewards a reading for placing probability on the correct candidate when its top choice is wrong, so it measures the correctness signal more finely than accuracy.

\section{Method}
\label{sec:method}

Labeled tasks are expensive to obtain, so the labeled set $\mathcal{D}$ is small, typically a few dozen tasks. A reading fitted on so few tasks can change noticeably when $\mathcal{D}$ is replaced by another sample. We therefore aim for a reading that is accurate on average, stays accurate across different labeled sets, and is more confident on the tasks it reads correctly than on those it reads incorrectly.

\subsection{Preliminaries}
\label{sec:prelim}

We split $\mathcal{D}$ into fitting tasks $\mathcal{D}_{\mathrm{fit}}$ and validation tasks $\mathcal{D}_{\mathrm{val}}$. Each fitting task contributes its correct implementation and one of its incorrect implementations. For every layer $\ell$, the direction $u_\ell \in \mathbb{R}^{d}$ is the first principal component of the hidden-state differences between the two implementations of each fitting pair, with its sign chosen so that the correct implementation scores higher in most pairs. The score of a candidate at layer $\ell$ is its projection onto this direction,
\begin{equation}
z^{(\ell)}_{t,k} = u_\ell^{\top} h_\ell(x_{t,k}).
\end{equation}
The directions are computed from $\mathcal{D}_{\mathrm{fit}}$ alone and are shared by the reading of Ribeiro et al.\ and by BayesLAT.

\citet{ribeiro2026internal} select the layer $\hat{\ell}$ whose scores pick the correct candidate most often on $\mathcal{D}_{\mathrm{val}}$ and predict $\hat{y}_t = \arg\max_k z^{(\hat{\ell})}_{t,k}$. With a few dozen validation tasks, the validation accuracy of each layer is a noisy estimate, and taking the maximum over $L$ such estimates overfits the selection criterion \citep{cawley2010overfitting}. The selected layer, and with it the accuracy of the reading, can therefore change when $\mathcal{D}$ changes. The reading also outputs scores rather than probabilities, so it cannot be evaluated by the NLL and provides no probabilistic confidence.

\subsection{Bayesian Linear Artificial Tomography (BayesLAT)}
\label{sec:bayeslat}

\begin{figure*}[t]
\centering
\includegraphics[width=\textwidth]{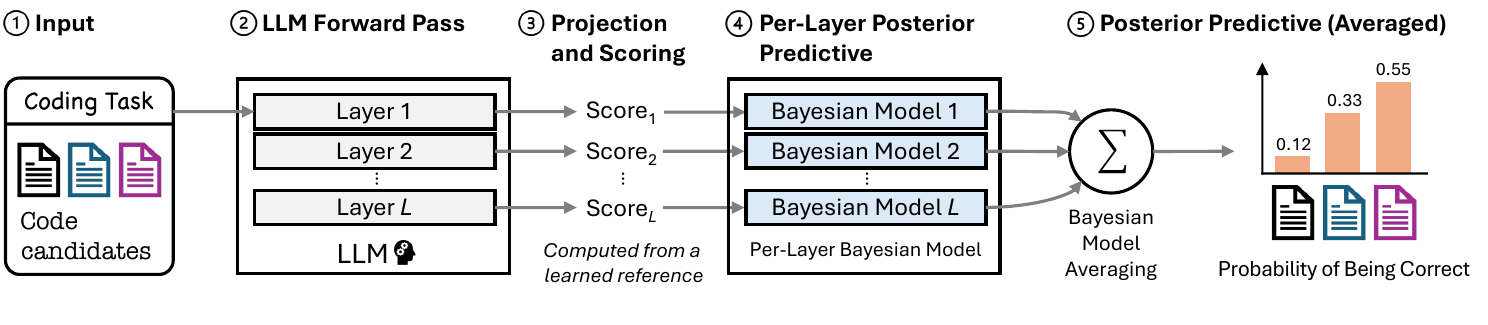}
\caption{Reading a new task with BayesLAT. Each candidate is scored at every layer by projecting its hidden state onto a direction learned from the fitting tasks. Each layer's Bayesian model turns the scores into probabilities, and Bayesian model averaging combines the layers into the final probability of each candidate.}
\label{fig:method}
\end{figure*}

BayesLAT treats the choice of layer as unknown. Each layer $\ell$ defines a model $M_\ell$, the hypothesis that the correct candidate depends only on the scores of layer $\ell$, and BayesLAT performs Bayesian inference within each model and then averages the models by their posterior probabilities \citep{hoeting1999bma}. Fig.~\ref{fig:method} shows how a new task is read. Every candidate is passed through the LLM once and projected onto the fixed directions to obtain one score per layer. The scores are mapped to per-layer probabilities, which are then averaged across layers. The directions and the per-layer posteriors are learned beforehand from $\mathcal{D}$.

Within each task, we center the scores and divide them by a per-layer scale,
\begin{equation}
\tilde{z}^{(\ell)}_{t,k} = \frac{z^{(\ell)}_{t,k} - \bar{z}^{(\ell)}_{t}}{\sigma_\ell},
\end{equation}
where $\bar{z}^{(\ell)}_{t}$ is the mean score of the task's candidates and $\sigma_\ell$ is the root mean square of the centered scores in $\mathcal{D}$. Centering does not change which candidate scores highest, and dividing by $\sigma_\ell$ makes the scores of different layers comparable in size. Model $M_\ell$ is a softmax over the candidate implementations of the task, also known as a conditional logit model, with a single parameter,
\begin{equation}
\begin{gathered}
p(y_t = k \mid \alpha_\ell, M_\ell) = \frac{\exp(\alpha_\ell \tilde{z}^{(\ell)}_{t,k})}{\sum_{j=1}^{K_t} \exp(\alpha_\ell \tilde{z}^{(\ell)}_{t,j})}, \\
\alpha_\ell \sim \mathcal{N}(0, \tau^2).
\end{gathered}
\label{eq:logit}
\end{equation}
The parameter $\alpha_\ell$ acts as an inverse temperature that converts the layer's scores into probabilities. The prior keeps $\alpha_\ell$ from growing without bound when the few labeled tasks are separated perfectly, much like weight decay, and a smaller $\tau$ constrains it more strongly. The posterior of $\alpha_\ell$ is computed from all of $\mathcal{D} = \mathcal{D}_{\mathrm{fit}} \cup \mathcal{D}_{\mathrm{val}}$, where fitting tasks have two candidates and validation tasks have four.

With a few dozen labeled tasks, $\alpha_\ell$ is not determined precisely, so BayesLAT keeps a distribution over it rather than a single value. This spread later makes the probabilities of an uncertain layer less extreme and enters the comparison of layers. We approximate the posterior of $\alpha_\ell$ with a Laplace approximation, which replaces it by a Gaussian centered at its peak whose width shrinks as the peak gets sharper. Let $\mathcal{L}_\ell(\alpha) = \sum_{t \in \mathcal{D}} \log p(y_t \mid \alpha, M_\ell)$ be the log-likelihood of layer $\ell$. Newton's method gives the posterior mode $\hat{\alpha}_\ell$, and the posterior is approximated by $\mathcal{N}(\hat{\alpha}_\ell, s_\ell^2)$ with $s_\ell^2 = (A_\ell + \tau^{-2})^{-1}$. Here $A_\ell = -\mathcal{L}_\ell''(\hat{\alpha}_\ell)$ is the observed information, which equals the variance of the scaled scores within each task under the fitted model, summed over tasks,
\begin{equation}
A_\ell = \sum_{t \in \mathcal{D}} \sum_{k=1}^{K_t} \hat{p}_{t,k} \left(\tilde{z}^{(\ell)}_{t,k} - \sum_{j=1}^{K_t} \hat{p}_{t,j}\, \tilde{z}^{(\ell)}_{t,j}\right)^{2},
\end{equation}
where $\hat{p}_{t,k} = p(y_t = k \mid \hat{\alpha}_\ell, M_\ell)$. The same approximation gives the log evidence of $M_\ell$,
\begin{equation}
\log p(\mathcal{D} \mid M_\ell) \approx \mathcal{L}_\ell(\hat{\alpha}_\ell) - \frac{\hat{\alpha}_\ell^2}{2\tau^2} - \frac{1}{2}\log\left(1 + \tau^2 A_\ell\right).
\end{equation}
For each layer, we choose $\tau$ by maximizing this evidence over a grid.

With a uniform prior over layers, the posterior probability of layer $\ell$ is
\begin{equation}
w_\ell = \frac{p(\mathcal{D} \mid M_\ell)}{\sum_{\ell'} p(\mathcal{D} \mid M_{\ell'})}.
\end{equation}
BayesLAT averages the posterior predictive distributions of the layers with these weights,
\begin{equation}
r_k(H_t) = \sum_{\ell} w_\ell \int \frac{\exp(\alpha \tilde{z}^{(\ell)}_{t,k})}{\sum_{j=1}^{K_t} \exp(\alpha \tilde{z}^{(\ell)}_{t,j})} \, \mathcal{N}(\alpha; \hat{\alpha}_\ell, s_\ell^2) \, d\alpha,
\label{eq:bma}
\end{equation}
and approximates the integral by Monte Carlo sampling. Because each layer's predictive distribution sums to one over the candidates, so does $r(H_t)$, and $r_k(H_t)$ is the probability that candidate $k$ is the correct one. The prediction $\hat{y}_t$ and the confidence $c_t$ follow from Section~\ref{sec:setup}.

In an idealized setting, the averaging in Eq.~\eqref{eq:bma} is optimal, as the following proposition states. BayesLAT is designed to approximate this optimal computation. The formal assumptions and the proof are given in Appendix A.

\begin{proposition}[Informal]
\label{prop:informal}
If the labels are generated by a layer model $M_\ell$ whose layer and parameter $\alpha_\ell$ are drawn from their priors, and the posteriors, the evidence, and the integral in Eq.~\eqref{eq:bma} are computed exactly, then $r_k(H_t) = p(y_t = k \mid \mathcal{D}, H_t)$. Hence, for any rule $\delta$ that selects a candidate from $\mathcal{D}$ and $H_t$, including the single-layer reading method of Section~\ref{sec:prelim},
\[
p(\hat{y}_t = y_t \mid \mathcal{D}, H_t) \ge p(\delta(\mathcal{D}, H_t) = y_t \mid \mathcal{D}, H_t),
\]
and for any reading $q$ that outputs probabilities from $\mathcal{D}$ and $H_t$,
\[
\mathbb{E}\left[-\log r_{y_t}(H_t) \mid \mathcal{D}, H_t\right] \le \mathbb{E}\left[-\log q_{y_t}(H_t) \mid \mathcal{D}, H_t\right].
\]
\end{proposition}

When the labeled tasks cannot tell which layer carries the correctness signal, weighting every layer by how well it explains these tasks is, under the model, never worse in expected accuracy or expected NLL than committing to one layer chosen from the same tasks.

\section{Experimental Setup}
\label{sec:experiments}

We first state the four research questions (Section~\ref{sec:rqs}) and then describe the benchmarks (Section~\ref{sec:benchmarks}), the models and their hidden states (Section~\ref{sec:models}), the baselines (Section~\ref{sec:baselines}), the evaluation protocol for each research question (Section~\ref{sec:protocol}), and the implementation details (Section~\ref{sec:implementation}).

\subsection{Research Questions}
\label{sec:rqs}

We evaluate BayesLAT on four research questions, using the method of \citet{ribeiro2026internal} (we call it SelectLAT) as the main baseline.

\textbf{RQ1 (Effectiveness).} Does BayesLAT identify the correct implementation more often than SelectLAT, and does it assign a higher probability to the correct implementation? This question compares the two readings under the evaluation protocol of \citet{ribeiro2026internal}.

\textbf{RQ2 (Labeled Set Size).} How do the accuracy and the stability of the two readings change as the number of labeled tasks decreases? A reading whose accuracy depends on which few tasks happen to be labeled cannot be relied on when labels are scarce.

\textbf{RQ3 (Contribution of Components).} How much of the effect of BayesLAT comes from choosing a layer by its evidence instead of its validation accuracy, and how much comes from averaging over layers? Separating the two shows which part of the method matters.

\textbf{RQ4 (Confidence).} Is BayesLAT more confident on the tasks it reads correctly than on those it reads incorrectly? Such confidence shows on which tasks the internal correctness signal can be trusted.

\subsection{Benchmarks}
\label{sec:benchmarks}

We use two benchmarks: HumanEval \citep{chen2021codex} and BigCodeBench \citep{zhuo2025bigcodebench}. Each coding task consists of a natural language description and four candidate Python implementations, exactly one of which passes all of the task's unit tests. The label of every implementation comes from running these tests.

From HumanEval \citep{chen2021codex}, a set of 164 hand-written programming problems with short reference solutions, we use a subset of 151 tasks. These are the tasks for which three small open models, Llama-3.2-3B-Instruct \citep{grattafiori2024llama}, Gemma-3-1B-IT \citep{gemma2025gemma3}, and Granite-3.3-2B-Instruct \citep{ibm2025granite33}, produced at least three incorrect implementations. Each task combines the reference solution with three of these incorrect implementations, which gives 604 programs.

\begin{figure}[t]
\centering
\includegraphics[width=\columnwidth]{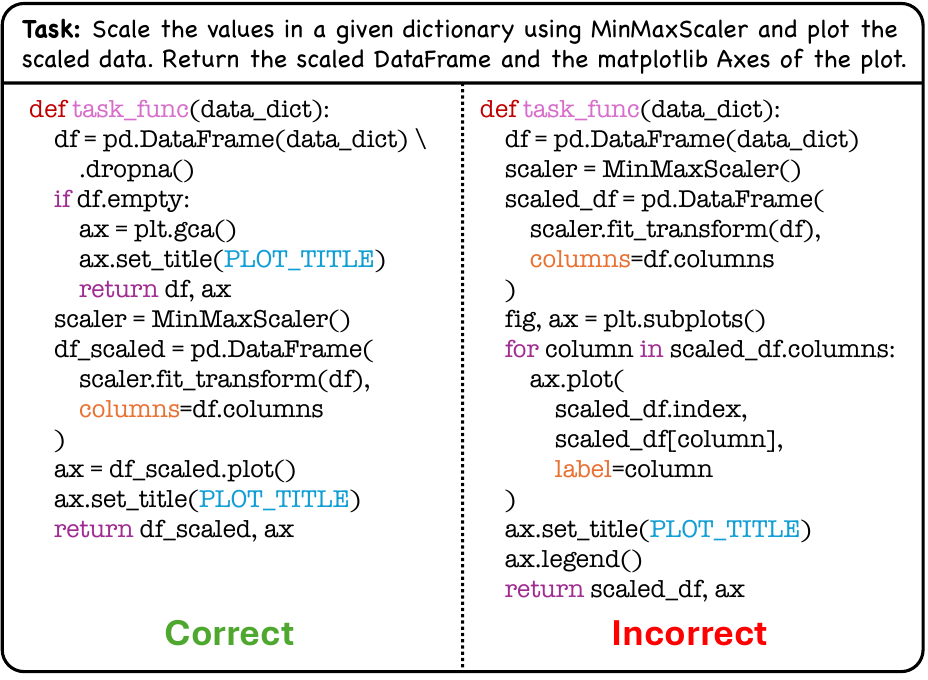}
\caption{A BigCodeBench task with its correct candidate and one of its incorrect candidates. The incorrect candidate neither removes rows with missing values nor handles an empty input.}
\label{fig:bcb-example}
\end{figure}

From BigCodeBench \citep{zhuo2025bigcodebench}, a set of 1,140 practical tasks that call functions from widely used libraries for data processing, visualization, and file and network operations, we use a subset of 457 tasks. These are the tasks on which GPT-4o \citep{openai2024gpt4o}, Gemini 2.0 Flash \citep{gemini2025gemini25}, and Llama-3.3-70B \citep{grattafiori2024llama} all failed. Each task combines the reference solution with three of their incorrect implementations, which gives 1,828 programs. Fig.~\ref{fig:bcb-example} shows one of these tasks. Both candidates use pandas, scikit-learn, and matplotlib in a reasonable way, but the incorrect one fails the tests because it neither removes rows with missing values nor handles an empty input.

We also use ten folds for each benchmark, each with disjoint fitting, validation, and test tasks. On HumanEval, each fold has 15 fitting, 15 validation, and 121 test tasks. On BigCodeBench, we randomly subsample the fitting and validation tasks of each fold to 15 each, using the fold index as the random seed, so that both benchmarks have the same small labeled set. There are 367 test tasks in every fold.

\subsection{Models and Hidden States}
\label{sec:models}

We read the hidden states of two open instruction-tuned models from different families, Qwen2.5-Coder-7B-Instruct \citep{hui2024qwen25coder} and Llama-3.2-3B-Instruct \citep{grattafiori2024llama}. Both models have 28 transformer layers, and we use the outputs of the last 27. The fitting pairs that define the directions consist of the task description followed by the code. The validation and test candidates are wrapped in a chat prompt that asks the model to consider the amount of correctness in the code and ends with ``The amount of correctness in the code is'' (Appendix B). The hidden state of a program is taken at the last token of its prompt.

We run both models in bfloat16 with the MPS backend of PyTorch on an Apple M2 Max. Our implementation of SelectLAT reproduces the accuracy that Ribeiro et al.\ report for Qwen2.5-Coder-7B-Instruct with their original split sizes, 59.6\% against their 60.7\% on HumanEval and 54.7\% against their 54.4\% on BigCodeBench.

\subsection{Baselines}
\label{sec:baselines}

SelectLAT is the main baseline. Because it outputs scores, we also compare with SelectLAT+T, which keeps the layer and the direction of SelectLAT and converts its scores into probabilities with a single temperature $T$ fitted by maximum likelihood on $\mathcal{D}$ \citep{guo2017calibration}. Platt scaling \citep{platt1999probabilistic}, which \citet{gros2025localized} apply to probes of code models, fits a slope and an intercept, but the intercept cancels when the probabilities are normalized over the candidates of a task, so SelectLAT+T is also Platt scaling of SelectLAT in our setting. SelectLAT+T makes the same predictions as SelectLAT and differs only in its probabilities, so it is the baseline for the NLL. For RQ3, BayesLAT (single layer) keeps the Bayesian model of BayesLAT but uses only the layer with the highest evidence instead of averaging over layers. All readings use the same directions and the same labeled tasks.

\subsection{Evaluation Protocol}
\label{sec:protocol}

For RQ1, we run all readings on the ten folds of both benchmarks with both models. We report the mean and the standard deviation of the top-1 accuracy and the NLL across folds. Because all readings use the same folds, we also count the folds on which BayesLAT is better than the baseline, here and in RQ4.

For RQ2, we draw labeled sets of $n$ fitting and $n$ validation tasks with $n \in \{5, 10, 15, 20, 25\}$ and use all remaining tasks of the benchmark for testing. For each $n$, we draw 50 random splits and report the mean, the standard deviation, and the minimum of the top-1 accuracy across splits. Each task keeps the same four candidates in every split and, when it is drawn as a fitting task, the same incorrect implementation in its pair. We run this study with Qwen2.5-Coder-7B-Instruct on both benchmarks.

For RQ3, we compare SelectLAT+T, BayesLAT (single layer), and BayesLAT on the folds of RQ1 with Qwen2.5-Coder-7B-Instruct and report the top-1 accuracy and the NLL. The step from the first to the second replaces validation accuracy with evidence as the criterion for choosing a layer, and the step from the second to the third replaces the single layer with the average over all layers.

For RQ4, we sort the test tasks $\mathcal{T}$ of each fold by the confidence of each reading. Keeping the $m$ most confident tasks gives a coverage of $m / |\mathcal{T}|$ and a risk equal to the error rate among the kept tasks. We report the area under the risk-coverage curve (AURC) \citep{geifman2019bias}, which is the mean risk over all coverages, and the largest coverage whose risk is at most 30\%, read directly from the test curve. A lower AURC and a higher coverage are better. The confidence of a probabilistic reading is its highest probability $c_t$, and the confidence of SelectLAT is the difference between its two highest scores.

\subsection{Implementation Details}
\label{sec:implementation}

For every layer, BayesLAT chooses $\tau$ from 17 values spaced evenly on a log scale between $10^{-1}$ and $10^{3}$ and finds the posterior mode with Newton's method. The integral in Eq.~\eqref{eq:bma} is approximated with 256 samples of $\alpha$ per layer. To fit $\alpha_\ell$, the fitting pairs are wrapped in the same chat prompt as the validation and test candidates. The hidden states of every program are extracted once and cached, and all readings are computed from the cache.

\section{Results}
\label{sec:results}

\subsection{RQ1: Effectiveness}
\label{sec:rq1}

\begin{table}[t]
\centering
\caption{Top-1 accuracy and NLL (mean $\pm$ standard deviation over ten folds) for RQ1. Sel.\ denotes SelectLAT, Sel.+T denotes SelectLAT+T, and Qwen and Llama denote Qwen2.5-Coder-7B-Instruct and Llama-3.2-3B-Instruct. The better value of each pair is in bold.}
\label{tab:rq1}
\footnotesize
\setlength{\tabcolsep}{3pt}
\begin{tabular}{lcccc}
\toprule
& \multicolumn{2}{c}{Accuracy (\%) $\uparrow$} & \multicolumn{2}{c}{NLL $\downarrow$} \\
\cmidrule(lr){2-3} \cmidrule(lr){4-5}
Model & Sel. & BayesLAT & Sel.+T & BayesLAT \\
\midrule
\rowcolor{gray!20} \multicolumn{5}{l}{\textit{HumanEval}} \\
Qwen & 59.6 $\pm$ 9.0 & \textbf{67.4 $\pm$ 7.2} & 0.98 $\pm$ 0.26 & \textbf{0.80 $\pm$ 0.09} \\
Llama & 40.7 $\pm$ 6.7 & \textbf{44.6 $\pm$ 5.9} & 1.33 $\pm$ 0.10 & \textbf{1.24 $\pm$ 0.07} \\
\midrule
\rowcolor{gray!20} \multicolumn{5}{l}{\textit{BigCodeBench}} \\
Qwen & 50.0 $\pm$ 9.8 & \textbf{55.9 $\pm$ 5.9} & 1.22 $\pm$ 0.19 & \textbf{1.11 $\pm$ 0.10} \\
Llama & 49.9 $\pm$ 10.7 & \textbf{57.0 $\pm$ 8.6} & 2.05 $\pm$ 2.44 & \textbf{1.15 $\pm$ 0.21} \\
\bottomrule
\end{tabular}
\end{table}

Table~\ref{tab:rq1} reports the top-1 accuracy and the NLL on the ten folds of each setting. BayesLAT picks the correct implementation more often than SelectLAT in all four settings, with gains of 7.8 and 3.9 percentage points on HumanEval and 5.9 and 7.1 on BigCodeBench for Qwen2.5-Coder-7B-Instruct and Llama-3.2-3B-Instruct, respectively. Its accuracy also varies less across folds in every setting. BayesLAT is better on 9 of the 10 folds for Llama-3.2-3B-Instruct on HumanEval and for Qwen2.5-Coder-7B-Instruct on BigCodeBench. For Llama-3.2-3B-Instruct on BigCodeBench, it is better on 6 folds and worse on 2, and for Qwen2.5-Coder-7B-Instruct on HumanEval, it is better on 5 folds and worse on 2, with ties on the remaining folds.

BayesLAT also assigns a higher probability to the correct implementation. Its NLL is lower than that of SelectLAT+T in all four settings and on 7 to 10 of the 10 folds. The largest difference occurs for Llama-3.2-3B-Instruct on BigCodeBench, where the mean NLL of SelectLAT+T is 2.05, which is worse than the NLL of $-\log(1/4) \approx 1.39$ obtained by giving each of the four candidates a probability of $1/4$. Most of this mean comes from one fold, on which SelectLAT+T reaches an NLL of 9.36 and BayesLAT reaches 1.54. On the other nine folds, the mean NLL is 1.24 for SelectLAT+T and 1.11 for BayesLAT.

\begin{rqbox}
\textbf{Answer to RQ1.} BayesLAT identifies the correct implementation more often than SelectLAT in all four settings, by 3.9 to 7.8 percentage points, and assigns a higher probability to it than SelectLAT+T.
\end{rqbox}

\subsection{RQ2: Labeled Set Size}
\label{sec:rq2}

\begin{figure}[t]
\centering
\includegraphics[width=\columnwidth]{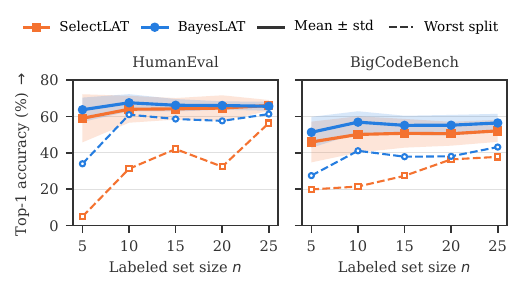}
\caption{Top-1 accuracy of Qwen2.5-Coder-7B-Instruct readings as a function of the labeled set size $n$, with $n$ fitting and $n$ validation tasks. Solid lines and bands show the mean $\pm$ standard deviation over 50 random splits, and dashed lines show the worst split.}
\label{fig:rq2}
\end{figure}

Fig.~\ref{fig:rq2} shows how the accuracy of the two readings changes with the size of the labeled set. At every size and on both benchmarks, BayesLAT varies less across splits than SelectLAT, and its worst split is better. The difference is largest with the fewest labels. With five fitting and five validation tasks on HumanEval, the worst split of SelectLAT reaches 5.0\%, far below the 25\% of a random choice, while the worst split of BayesLAT reaches 34.0\%.

On HumanEval, SelectLAT catches up in mean accuracy as the labeled set grows, and at $n = 25$ the two readings have nearly the same mean accuracy, 66.1\% for SelectLAT and 65.7\% for BayesLAT. On BigCodeBench, BayesLAT stays ahead in mean accuracy at every size, by 4.3 percentage points at $n = 25$.

\begin{rqbox}
\textbf{Answer to RQ2.} BayesLAT is more stable than SelectLAT at every labeled set size, with a smaller spread and a better worst case across splits. Its advantage in mean accuracy is largest with few labels.
\end{rqbox}

\subsection{RQ3: Contribution of Components}
\label{sec:rq3}

\begin{table}[t]
\centering
\caption{Top-1 accuracy (\%, mean $\pm$ standard deviation over ten folds) and NLL of the ablation for Qwen2.5-Coder-7B-Instruct. Sel.+T denotes SelectLAT+T.}
\label{tab:rq3}
\footnotesize
\setlength{\tabcolsep}{2pt}
\begin{tabular}{lcccc}
\toprule
& \multicolumn{2}{c}{HumanEval} & \multicolumn{2}{c}{BigCodeBench} \\
\cmidrule(lr){2-3} \cmidrule(lr){4-5}
Method & Acc. $\uparrow$ & NLL $\downarrow$ & Acc. $\uparrow$ & NLL $\downarrow$ \\
\midrule
Sel.+T & 59.6 $\pm$ 9.0 & 0.98 & 50.0 $\pm$ 9.8 & 1.22 \\
BayesLAT (single layer) & 63.3 $\pm$ 8.0 & 0.85 & 53.2 $\pm$ 9.0 & 1.13 \\
BayesLAT & \textbf{67.4 $\pm$ 7.2} & \textbf{0.80} & \textbf{55.9 $\pm$ 5.9} & \textbf{1.11} \\
\bottomrule
\end{tabular}
\end{table}

Table~\ref{tab:rq3} separates the two components of BayesLAT. Choosing the layer by evidence instead of validation accuracy raises the accuracy by 3.7 percentage points on HumanEval and 3.2 on BigCodeBench, and it accounts for most of the reduction in NLL, from 0.98 to 0.85 and from 1.22 to 1.13. Averaging over layers adds another 4.1 and 2.7 percentage points. Each step also lowers the standard deviation across folds, which falls from 9.0 to 8.0 to 7.2 on HumanEval and from 9.8 to 9.0 to 5.9 on BigCodeBench.

\begin{rqbox}
\textbf{Answer to RQ3.} Both components contribute. Choosing the layer by evidence provides about half of the accuracy gain and most of the NLL gain, and averaging over layers provides the rest of the accuracy gain and further reduces the variation across folds.
\end{rqbox}

\subsection{RQ4: Confidence}
\label{sec:rq4}

\begin{table}[t]
\centering
\caption{AURC and coverage at an error rate of at most 30\% (Cov@30), in \%, as mean $\pm$ standard deviation over ten folds. Sel.\ denotes SelectLAT with the score margin as confidence, and Sel.+T denotes SelectLAT+T. The best value in each group is in bold.}
\label{tab:rq4}
\scriptsize
\setlength{\tabcolsep}{1pt}
\begin{tabular*}{\columnwidth}{@{\extracolsep{\fill}}lcccccc}
\toprule
& \multicolumn{3}{c}{AURC $\downarrow$} & \multicolumn{3}{c}{Cov@30 $\uparrow$} \\
\cmidrule(lr){2-4} \cmidrule(lr){5-7}
Model & Sel. & Sel.+T & BayesLAT & Sel. & Sel.+T & BayesLAT \\
\midrule
\rowcolor{gray!20} \multicolumn{7}{l}{\textit{HumanEval}} \\
Qwen & 21.7$\pm$10.9 & 22.3$\pm$11.2 & \textbf{13.2$\pm$4.4} & 70.3$\pm$28.2 & 70.7$\pm$27.9 & \textbf{89.2$\pm$9.7} \\
Llama & 48.5$\pm$10.4 & 48.6$\pm$10.8 & \textbf{43.7$\pm$7.1} & 11.0$\pm$11.9 & 10.9$\pm$11.7 & \textbf{18.2$\pm$14.4} \\
\midrule
\rowcolor{gray!20} \multicolumn{7}{l}{\textit{BigCodeBench}} \\
Qwen & 36.4$\pm$11.0 & 36.3$\pm$11.0 & \textbf{28.6$\pm$7.1} & 34.1$\pm$30.0 & 35.6$\pm$29.4 & \textbf{54.4$\pm$22.3} \\
Llama & 36.0$\pm$13.7 & 37.9$\pm$12.7 & \textbf{26.6$\pm$10.0} & 39.6$\pm$29.7 & 33.3$\pm$28.3 & \textbf{56.1$\pm$28.2} \\
\bottomrule
\end{tabular*}
\end{table}

\begin{figure}[t]
\centering
\includegraphics[width=\columnwidth]{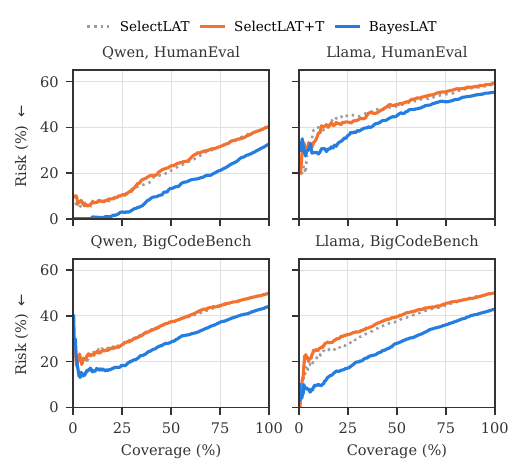}
\caption{Risk-coverage curves averaged over ten folds. Keeping the most confident test tasks gives the coverage on the horizontal axis and the error rate among the kept tasks on the vertical axis. The area under each curve is the AURC.}
\label{fig:rq4}
\end{figure}

Table~\ref{tab:rq4} reports how well each reading ranks the test tasks by its confidence. BayesLAT has the lowest AURC in all four settings and is better than both baselines on 7 to 10 of the 10 folds. For Qwen2.5-Coder-7B-Instruct on HumanEval, its AURC of 13.2 is about 40\% lower than the 21.7 of SelectLAT. Fig.~\ref{fig:rq4} shows that this advantage holds along almost the entire curve. In all four settings, the curve of BayesLAT lies below both baselines at nearly every coverage, and for Qwen2.5-Coder-7B-Instruct on HumanEval, BayesLAT makes almost no errors on its 25\% most confident tasks. The only exception is the 15\% most confident tasks of Llama-3.2-3B-Instruct on HumanEval, where the three curves cross. The curves of the two baselines nearly coincide, so converting the scores of the selected layer into probabilities does not by itself make the confidence more useful.

At an error rate of at most 30\%, BayesLAT keeps more test tasks than both baselines in all four settings, on 5 to 9 of the 10 folds depending on the setting and the baseline. For Qwen2.5-Coder-7B-Instruct, it keeps 89.2\% of the HumanEval tasks instead of at most 70.7\%, and 54.4\% of the BigCodeBench tasks instead of at most 35.6\%. For Llama-3.2-3B-Instruct on HumanEval, all readings keep few tasks, 18.2\% for BayesLAT, because the accuracy of this model stays below 45\% (Table~\ref{tab:rq1}).

\begin{rqbox}
\textbf{Answer to RQ4.} Ranking the test tasks by the confidence of BayesLAT gives fewer errors among the most confident tasks than ranking them by the confidence of SelectLAT, so more tasks can be kept at the same error rate.
\end{rqbox}

\section{Limitations}
\label{sec:limitations}

We read the hidden states of only two LLMs, Qwen2.5-Coder-7B-Instruct and Llama-3.2-3B-Instruct, both with at most seven billion parameters. Larger models have more layers and may represent code correctness differently, so the gain of BayesLAT over selecting a single layer may differ for them. We also study the effect of the labeled set size (RQ2) and the contribution of the two components of BayesLAT (RQ3) only with Qwen2.5-Coder-7B-Instruct.

Both benchmarks are filtered subsets. The HumanEval tasks are those on which three small models produced incorrect implementations, and the BigCodeBench tasks are those on which three strong models all failed. All incorrect candidates therefore come from a few specific models, and our results may not hold for tasks that most models solve or for incorrect implementations from other sources.

BayesLAT assumes that exactly one candidate of each task is correct, so its probabilities only compare the candidates with one another and cannot indicate that no candidate is correct.

\section{Conclusion}
\label{sec:conclusion}

When only a few dozen labeled tasks are available, the existing reading method must select one layer from a small validation set, and its result depends on which tasks happen to be labeled. BayesLAT performs Bayesian inference on the correctness scores of every layer and combines the layers by Bayesian model averaging, which yields a probability distribution over the candidate implementations of a task. On two benchmarks and two LLMs, BayesLAT identifies the correct implementation more often than the existing reading and assigns a higher probability to it. It is more stable across labeled sets, with the largest advantage when labeled tasks are scarce, and both the evidence-based choice of layers and the averaging over layers contribute to this gain. Ranking tasks by its confidence also leaves fewer errors among the most confident tasks. Accounting for the uncertainty in how the internal representation is read thus makes the correctness signal of an LLM more reliable to read from few labels.

Our study covers two LLMs with at most seven billion parameters and filtered subsets of two benchmarks, and extending it to larger models, broader tasks, and incorrect implementations from other sources would show how far the findings generalize. BayesLAT also assumes that exactly one candidate of each task is correct, so its probabilities compare the candidates with one another. Estimating the absolute probability that each candidate is correct would allow a reading to handle tasks in which no candidate or several candidates are correct. The confidence of BayesLAT could also be turned into decisions to accept or reject generated code with a bound on the error rate among accepted programs, for example through selective generation \citep{jeong2026selective} or conformal risk control \citep{angelopoulos2024conformal}.

\section*{Acknowledgments}
\label{sec:acknowledgments}

This work was supported in part by the Natural Sciences and Engineering Research Council of Canada, in part by the Digital Research Alliance of Canada, and in part by the Faculty of Engineering at the University of Ottawa. We also thank Professor Mehrdad Sabetzadeh for his course, \textit{Applications of NLP and ML in Software Engineering}, which provided inspiration for this research.

\bibliography{references}

@inproceedings{ribeiro2026internal,
  author    = {Ribeiro, Francisco and Spiess, Claudio and Devanbu, Premkumar and Nadi, Sarah},
  title     = {On {LLMs}' Internal Representation of Code Correctness},
  booktitle = {Proceedings of the 2026 IEEE/ACM 48th International Conference on Software Engineering},
  pages     = {1160--1172},
  year      = {2026}
}

@article{cawley2010overfitting,
  author  = {Cawley, Gavin C and Talbot, Nicola LC},
  title   = {On Over-fitting in Model Selection and Subsequent Selection Bias in Performance Evaluation},
  journal = {Journal of Machine Learning Research},
  volume  = {11},
  pages   = {2079--2107},
  year    = {2010}
}

@article{hoeting1999bma,
  author  = {Hoeting, Jennifer A and Madigan, David and Raftery, Adrian E and Volinsky, Chris T},
  title   = {Bayesian model averaging: a tutorial (with comments by M. Clyde, David Draper and EI George, and a rejoinder by the authors},
  journal = {Statistical Science},
  volume  = {14},
  number  = {4},
  pages   = {382--417},
  year    = {1999},
  publisher={Institute of Mathematical Statistics}
}

@article{chen2021codex,
  author  = {Chen, Mark and Tworek, Jerry and Jun, Heewoo and Yuan, Qiming and Pinto, Henrique Ponde De Oliveira and Kaplan, Jared and Edwards, Harri and Burda, Yuri and Joseph, Nicholas and Brockman, Greg and others},
  title   = {Evaluating Large Language Models Trained on Code},
  journal = {arXiv preprint arXiv:2107.03374},
  year    = {2021}
}

@inproceedings{zhuo2025bigcodebench,
  title={{BigCodeBench}: Benchmarking Code Generation With Diverse Function Calls and Complex Instructions},
  author={Zhuo, Terry Yue and Vu, Minh Chien and Chim, Jenny and Hu, Han and Yu, Wenhao and Widyasari, Ratnadira and Yusuf, Imam Nur Bani and Zhan, Haolan and He, Junda and Paul, Indraneil and others},
  booktitle={International Conference on Learning Representations},
  volume={2025},
  pages={66602--66656},
  year={2025}
}

@article{hui2024qwen25coder,
  title={{Qwen2.5-Coder} Technical Report},
  author={Hui, Binyuan and Yang, Jian and Cui, Zeyu and Yang, Jiaxi and Liu, Dayiheng and Zhang, Lei and Liu, Tianyu and Zhang, Jiajun and Yu, Bowen and Lu, Keming and others},
  journal={arXiv preprint arXiv:2409.12186},
  year={2024}
}

@article{grattafiori2024llama,
  title={The {Llama} 3 Herd of Models},
  author={Grattafiori, Aaron and Dubey, Abhimanyu and Jauhri, Abhinav and Pandey, Abhinav and Kadian, Abhishek and Al-Dahle, Ahmad and Letman, Aiesha and Mathur, Akhil and Schelten, Alan and Vaughan, Alex and others},
  journal={arXiv preprint arXiv:2407.21783},
  year={2024}
}

@inproceedings{guo2017calibration,
  title={On Calibration of Modern Neural Networks},
  author={Guo, Chuan and Pleiss, Geoff and Sun, Yu and Weinberger, Kilian Q},
  booktitle={International Conference on Machine Learning},
  pages={1321--1330},
  year={2017},
  organization={PMLR}
}

@inproceedings{geifman2019bias,
  title={Bias-Reduced Uncertainty Estimation for Deep Neural Classifiers},
  author={Yonatan Geifman and Guy Uziel and Ran El-Yaniv},
  booktitle={International Conference on Learning Representations},
  year={2019}
}

@article{gemma2025gemma3,
  title={Gemma 3 Technical Report},
  author={Team, Gemma and Kamath, Aishwarya and Ferret, Johan and Pathak, Shreya and Vieillard, Nino and Merhej, Ramona and Perrin, Sarah and Matejovicova, Tatiana and Ram{\'e}, Alexandre and Rivi{\`e}re, Morgane and others},
  journal={arXiv preprint arXiv:2503.19786},
  year={2025}
}

@misc{ibm2025granite33,
  author       = {{IBM Granite Team}},
  title        = {{Granite-3.3-2B-Instruct}},
  howpublished = {\url{https://huggingface.co/ibm-granite/granite-3.3-2b-instruct}},
  year         = {2025}
}

@article{openai2024gpt4o,
  title={{GPT-4o} System Card},
  author={Hurst, Aaron and Lerer, Adam and Goucher, Adam P and Perelman, Adam and Ramesh, Aditya and Clark, Aidan and Ostrow, AJ and Welihinda, Akila and Hayes, Alan and Radford, Alec and others},
  journal={arXiv preprint arXiv:2410.21276},
  year={2024}
}

@article{gemini2025gemini25,
  title={Gemini 2.5: Pushing the Frontier with Advanced Reasoning, Multimodality, Long Context, and Next Generation Agentic Capabilities},
  author={Comanici, Gheorghe and Bieber, Eric and Schaekermann, Mike and Pasupat, Ice and Sachdeva, Noveen and Dhillon, Inderjit and Blistein, Marcel and Ram, Ori and Zhang, Dan and Rosen, Evan and others},
  journal={arXiv preprint arXiv:2507.06261},
  year={2025}
}

@inproceedings{spiess2025calibration,
  title={Calibration and Correctness of Language Models for Code},
  author={Spiess, Claudio and Gros, David and Pai, Kunal Suresh and Pradel, Michael and Rabin, Md Rafiqul Islam and Alipour, Amin and Jha, Susmit and Devanbu, Prem and Ahmed, Toufique},
  booktitle={2025 IEEE/ACM 47th International Conference on Software Engineering (ICSE)},
  pages={540--552},
  year={2025},
  organization={IEEE}
}

@inproceedings{jeong2026selective,
  title={Towards Functional Correctness of Code Models with Selective Generation},
  author={Jaewoo Jeong and Taesoo Kim and Sangdon Park},
  booktitle={Proceedings of the 43rd International Conference on Machine Learning},
  year={2026}
}

@article{zou2023repe,
  title={Representation Engineering: A Top-Down Approach to {AI} Transparency},
  author={Zou, Andy and Phan, Long and Chen, Sarah and Campbell, James and Guo, Phillip and Ren, Richard and Pan, Alexander and Yin, Xuwang and Mazeika, Mantas and Dombrowski, Ann-Kathrin and others},
  journal={arXiv preprint arXiv:2310.01405},
  year={2023}
}

@article{ribeiro2026robustness,
  title={On the Robustness of {LLMs}' Internal Representation of Code Correctness},
  author={Ribeiro, Francisco and Abdulsattar, Sohaila and Gonzalez, Renata and Kassem, Mahmoud and Nadi, Sarah},
  journal={arXiv preprint arXiv:2608.08266},
  year={2026}
}

@article{kadavath2022know,
  title={Language Models (Mostly) Know What They Know},
  author={Kadavath, Saurav and Conerly, Tom and Askell, Amanda and Henighan, Tom and Drain, Dawn and Perez, Ethan and Schiefer, Nicholas and Hatfield-Dodds, Zac and DasSarma, Nova and Tran-Johnson, Eli and others},
  journal={arXiv preprint arXiv:2207.05221},
  year={2022}
}

@article{bui2025openia,
  title={Correctness Assessment of Code Generated by Large Language Models Using Internal Representations},
  author={Bui, Tuan-Dung and Vu, Thanh Trong and Nguyen, Thu-Trang and Nguyen, Son and Vo, Hieu Dinh},
  journal={Journal of Systems and Software},
  pages={112570},
  year={2025},
  publisher={Elsevier}
}

@article{vu2025autoprobe,
  title={Model-Agnostic Correctness Assessment for LLM-Generated Code via Dynamic Internal Representation Selection},
  author={Vu, Thanh Trong and Bui, Tuan-Dung and Nguyen, Thu-Trang and Nguyen, Son and Vo, Hieu Dinh},
  journal={arXiv preprint arXiv:2510.02934},
  year={2025}
}

@inproceedings{huang2025pttrust,
  title={Risk Assessment Framework for Code {LLMs} via Leveraging Internal States},
  author={Huang, Yuheng and Ma, Lei and Nishikino, Keizaburo and Akazaki, Takumi},
  booktitle={Proceedings of the 33rd ACM International Conference on the Foundations of Software Engineering},
  pages={432--443},
  year={2025}
}

@article{gros2025localized,
  title={Localized Calibrated Uncertainty in Code Language Models},
  author={Gros, David and Devanbu, Prem},
  journal={arXiv preprint arXiv:2512.24560},
  year={2025}
}

@article{belinkov2022probing,
  title={Probing Classifiers: Promises, Shortcomings, and Advances},
  author={Belinkov, Yonatan},
  journal={Computational Linguistics},
  volume={48},
  number={1},
  pages={207--219},
  year={2022}
}

@article{mackay1992bayesian,
  title={Bayesian Interpolation},
  author={MacKay, David JC},
  journal={Neural Computation},
  volume={4},
  number={3},
  pages={415--447},
  year={1992},
  publisher={MIT Press, One Rogers Street, Cambridge, MA 02142-1209, USA journals-info~…}
}

@article{platt1999probabilistic,
  title={Probabilistic Outputs for Support Vector Machines and Comparisons to Regularized Likelihood Methods},
  author={Platt, John and others},
  journal={Advances in Large Margin Classifiers},
  volume={10},
  number={3},
  pages={61--74},
  year={1999},
  publisher={Cambridge, MA}
}

@article{barke2023grounded,
  title={Grounded {Copilot}: How Programmers Interact with Code-Generating Models},
  author={Barke, Shraddha and James, Michael B and Polikarpova, Nadia},
  journal={Proceedings of the ACM on Programming Languages},
  volume={7},
  number={OOPSLA1},
  pages={85--111},
  year={2023},
  publisher={ACM, New York, NY, USA}
}

@article{fu2025security,
  title={Security Weaknesses of {Copilot}-Generated Code in {GitHub} Projects: An Empirical Study},
  author={Fu, Yujia and Liang, Peng and Tahir, Amjed and Li, Zengyang and Shahin, Mojtaba and Yu, Jiaxin and Chen, Jinfu},
  journal={ACM Transactions on Software Engineering and Methodology},
  volume={34},
  number={8},
  pages={1--34},
  year={2025},
  publisher={ACM, New York, NY}
}

@inproceedings{angelopoulos2024conformal,
  title={Conformal risk control},
  author={Angelopoulos, Anastasios and Bates, Stephen and Fisch, Adam and Lei, Lihua and Schuster, Tal},
  booktitle={International Conference on Learning Representations},
  volume={2024},
  pages={55198--55218},
  year={2024}
}

\end{document}